\documentclass[letterpaper,journal]{IEEEtran}
\usepackage{cite}
\usepackage{amsmath,amssymb,amsfonts}
\usepackage{algorithm}
\usepackage{algorithmic}
\usepackage{array}
\usepackage{graphicx}
\usepackage{booktabs}
\usepackage{multirow}
\usepackage{textcomp}
\usepackage{stfloats}
\usepackage{placeins}
\usepackage{url}
\usepackage{xcolor}
\usepackage[hidelinks]{hyperref}
\usepackage{orcidlink}
\newcommand{\journalname}{IEEE Transactions on Intelligent Transportation Systems}

\newcommand{\pC}{p^{\mathrm{C0}}}
\newcommand{\pK}{p^{\mathrm{copy}}}

\begin{document}
\title{OccCopy: History-Anchored Token Copying\\ for Occupancy World Models}
\author{Han~Huang\orcidlink{0009-0006-9396-0642},
Dingkang~Yang\orcidlink{0000-0003-1829-5671},
Peng~Sun\orcidlink{0000-0001-8356-1329},~\IEEEmembership{Senior Member,~IEEE,}
Lulu~Guo\orcidlink{0000-0003-2285-2469},~\IEEEmembership{Member,~IEEE,}
Yang~Liu\orcidlink{0000-0002-1312-0146},~\IEEEmembership{Member,~IEEE,}
Azzedine~Boukerche\orcidlink{0000-0002-3851-9938},~\IEEEmembership{Fellow,~IEEE,}
Hong~Chen\orcidlink{0000-0002-1724-8649},~\IEEEmembership{Fellow,~IEEE}%
\thanks{This work was supported in part by the National Natural Science Foundation of China under Grant 62603512, Grant 62672351, and Grant W2611086. (Corresponding author: Yang Liu.)}%
\thanks{Han Huang, Lulu Guo, Yang Liu, and Hong Chen are with the College of Electronic and Information Engineering, Tongji University, Shanghai 201804, China (e-mail: \mbox{2531928@tongji.edu.cn}; guoll21@tongji.edu.cn; \mbox{yangliu25@tongji.edu.cn}; chenhong2019@tongji.edu.cn).}%
\thanks{Dingkang Yang is with the College of Intelligent Robotics and Advanced Manufacturing, Fudan University, Shanghai 200433, China, and also with the Multimedia Laboratory (MMLab), the Chinese University of Hong Kong, Hong Kong SAR, China (e-mail: dkyang20@fudan.edu.cn).}%
\thanks{Peng Sun is with the Division of Natural and Applied Sciences, Duke Kunshan University, Suzhou, China (e-mail: peng.sun568@dukekunshan.edu.cn).}%
\thanks{Azzedine Boukerche is with the School of Electrical Engineering and Computer Science, University of Ottawa, Ottawa, ON K1N 6N5, Canada (e-mail: aboukerc@uOttawa.ca).}%
}
\markboth{\journalname}{Huang \MakeLowercase{\textit{et al.}}: OccCopy: History-Anchored Token Copying for Occupancy World Models}
\maketitle

\begin{abstract}
Occupancy world models forecast how road users and infrastructure will occupy the space around an automated vehicle, so that candidate trajectories can be checked for collisions. Because most occupied space is static, much of the future is the observed past seen from a new viewpoint. We exploit and examine this property on Occ3D-nuScenes. We propose OccCopy, a copy head with 23,522 parameters for autoregressive token-based world models. At every step, our head warps the last observed frame into the ego frame predicted by the base model, lets each cell point to aligned tokens nearby, and mixes the copied and the base token distributions through a learned spatial gate. Attached to a frozen base model that predicts its own ego motion, our head raises the mean intersection over union from 17.49 to 18.20 percent, mainly on vehicles and small objects. We further show that pasting the static voxels of the aligned last frame reaches 18.47 percent without training and 18.90 percent together with our head, and that our feature-level variant raises the continuous-latent I$^2$-World from 39.69 to 41.21 percent under ground-truth ego motion. We then translate the last observed frame with the ground-truth future ego pose and obtain 39.20 percent with the full pose and 33.66 percent with a planar pose, comparable to methods receiving the same pose information, but only 17.56 percent with a predicted pose. Finally, we identify a discretization artifact in a common collision metric and recommend the predicted-ego setting as the primary benchmark.
\end{abstract}


\section{Introduction}
\label{sec:intro}
\IEEEPARstart{A}{utomated} vehicles have to anticipate how the space around them will be occupied before they commit to a trajectory. Three-dimensional (3D) semantic occupancy describes this space with voxels that are free or carry a semantic class, and can be compared directly with the footprint of a candidate trajectory~\cite{occ3d,openoccupancy,surroundocc}. Occupancy world models forecast this representation from past observations and are increasingly used to couple scene forecasting with motion planning~\cite{occworld,occllama,driveoccworld}. Forecasts of surrounding vehicles~\cite{mozaffari2022} inform highway motion planning~\cite{claussmann2020}, and critical driving situations form the scenario libraries used to test connected and automated vehicles~\cite{fengtesting}.

On Occ3D-nuScenes~\cite{occ3d,nuscenes}, reported forecasting accuracy has grown within two years from 17.14 mean intersection over union (mIoU) for OccWorld~\cite{occworld} to 47.40 mIoU with ground-truth (GT) future ego trajectories~\cite{gast}. Two facts make these numbers hard to interpret. Most occupied voxels belong to static structure (more than 92.7\% according to~\cite{come}), so most of the future is the past seen from a new viewpoint. Many recent results also condition the forecast on the GT future ego trajectory, which tells the model exactly where that viewpoint will be~\cite{dome,come,i2world,gast}, whereas a deployed vehicle has to forecast under its own prediction of where it will be.

Exploiting this redundancy is less simple than it appears. A deployed model has to align the past with a future viewpoint that it only predicts, so every error of the predicted ego pose displaces the copied structure, increasingly with the horizon. Moving objects must not be copied at their old positions, so the model has to decide where the past is still valid, and a token-based world model can only express copied content through its tokenizer. Feature-level history readers leave all of these decisions to the network; in our ablation, such a reader with four times more parameters than our head gains only 0.26 mIoU over its base model (Section~\ref{sec:exp}). On the evaluation side, a GT future pose reduces a large part of the forecast to motion compensation, but no baseline quantifies this part on Occ3D, and GT-ego methods receive different pose information, from planar waypoints to full 6-DoF poses, which makes their numbers hard to compare.

\begin{figure}[t]
\centering
\includegraphics[width=0.82\linewidth]{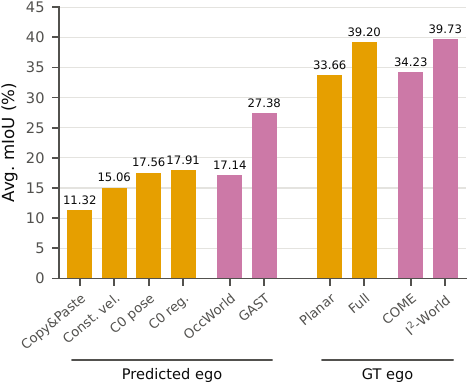}
\caption{Training-free copy of the last observed frame with predicted or GT ego poses (orange) and published methods (purple). mIoU is averaged over 1, 2 and 3\,s. C0 reg.: C0's pose registered to the history; Planar: GT $x$, $y$ and yaw; Full: GT 6-DoF pose.}
\label{fig:ladder}
\end{figure}

We therefore ask (i) whether a forecasting model can profit from copying what it has already observed, using only its \emph{own} ego prediction, and (ii) how much of the reported GT-ego accuracy ego-motion compensation alone explains. For (i), we attach a copy mechanism in the spirit of pointer-generator networks~\cite{pointernet,copynet,pointergen} to a frozen autoregressive token-based world model: the last observed frame is warped into the predicted future ego frame, every output cell attends over aligned tokens in its neighbourhood, and a spatial gate decides how much to copy. We find that older frames do not improve on the last one, that a training-free paste of static voxels complements the learned head, and that a feature-level variant transfers to the continuous-latent I$^2$-World~\cite{i2world}. For (ii), we warp the last observed frame with a ladder of pose sources (Fig.~\ref{fig:ladder}), match the result to the pose information that each GT-ego method receives, and bound its score with the camera visibility of the labels. Our contributions are as follows.
\begin{itemize}
\item We propose OccCopy, a 23.5K-parameter copy head that lets a frozen world model reuse pose-aligned observations under its own ego prediction; it improves its base by +0.70 mIoU, reaches 18.90 together with a static-voxel paste, and adds +1.52 to I$^2$-World as a feature-level variant.
\item We introduce a training-free pose-copy baseline that reaches 39.20 mIoU with the full and 33.66 with a planar GT pose, compare it with GT-ego methods that receive the same pose information, and bound its score between 31.77 and 39.20 through the visibility of the labels.
\item We evaluate the ego trajectories of the models we run with a common $t_0$-aligned open-loop protocol, identify a discretization artifact in the widely used box-collision metric that inflates collision rates of stationary vehicles, and derive recommendations for reporting occupancy forecasting under predicted and GT future ego trajectories.
\end{itemize}

The rest of this paper is organized as follows. Section~\ref{sec:related} reviews related work, and Section~\ref{sec:problem} formulates the task and the base model. Section~\ref{sec:method} presents OccCopy, and Section~\ref{sec:analysis} analyses what ego-motion compensation explains and how planning is evaluated. Section~\ref{sec:exp} reports the experiments, Section~\ref{sec:discussion} discusses the findings, and Section~\ref{sec:conclusion} concludes the paper.

\section{Related Work}
\label{sec:related}
\subsection{Occupancy Perception and World Models}
BEVFormer~\cite{bevformer} and FIERY~\cite{fiery} established bird's-eye-view perception and forecasting from cameras. Occ3D~\cite{occ3d}, OpenOccupancy~\cite{openoccupancy} and SurroundOcc~\cite{surroundocc} extended the output to dense 3D semantic occupancy, and Cam4DOcc~\cite{cam4docc} defined 4D occupancy forecasting with a static-world baseline. Camera-based occupancy networks have since improved depth and semantic cues~\cite{geocc,dsocc}, and BEV models fuse past frames recurrently~\cite{onlinebev} or predict scene motion on a grid~\cite{bevmotion}. Among driving world models, which range from video generation~\cite{gaia1,drivewm} to occupancy, OccWorld~\cite{occworld} tokenizes occupancy with a VQ-VAE~\cite{vqvae} and forecasts scene and ego tokens autoregressively. OccLLaMA~\cite{occllama} and Occ-LLM~\cite{occllm} use language-model backbones, RenderWorld~\cite{renderworld} and CascadeOcc~\cite{cascadeocc} improve the tokenizer, and OccSora~\cite{occsora}, DOME~\cite{dome}, COME~\cite{come}, UniScene~\cite{uniscene} and OccWAM~\cite{occwam} use diffusion or flow matching. I$^2$-World~\cite{i2world}, OccTENS~\cite{occtens}, DTT and ADTT~\cite{dtt,adtt} and GAST~\cite{gast} change the representation or generation scheme, and Drive-OccWorld~\cite{driveoccworld} plans on forecast occupancy. Driving world models have also been combined with model predictive control~\cite{wmmpc} and with embedded vehicle dynamics~\cite{vdewm}. Closest to our use of history, DFIT-OccWorld~\cite{dfit} transforms past observations with the ego pose for static voxels and warps dynamic voxels with predicted flow; our static paste applies the static part of this idea without training, whereas our head copies in token space under a learned per-cell gate. Several works observe large differences between GT and predicted ego trajectories~\cite{come,gast,sparseworldtc}; the triplane ablation of~\cite{adtt} compensates ego motion in latent space, and FreeOcc~\cite{freeocc} reports a static-copy bound on a sensor-visible, class-agnostic benchmark, but none of them reports a voxel-level copy with the GT future pose on Occ3D.

\subsection{Copy Mechanisms and Frozen-Model Adapters}
Pointer networks~\cite{pointernet} predict a distribution over input positions, and CopyNet and pointer-generator models~\cite{copynet,pointergen} combine copying from the input with generating tokens from a vocabulary. We transfer this idea to spatial token grids whose ``input positions'' are ego-motion-aligned history tokens. Like zero-initialized adapters such as ControlNet~\cite{controlnet}, our head leaves the frozen base model unchanged when its gate is closed, so gains can be attributed to the head.

\subsection{Evaluation of Driving Models}
Simple baselines have exposed weaknesses of driving benchmarks: ray tracing over aggregated sweeps is competitive for LiDAR forecasting~\cite{khurana}, and ego status alone is strong for open-loop planning on nuScenes~\cite{admlp,egostatus}, where planners such as ST-P3~\cite{stp3}, UniAD~\cite{uniad} and VAD~\cite{vad} use different metric conventions. Our analysis plays the same role for GT-ego occupancy forecasting.

\section{Problem Formulation}
\label{sec:problem}
\textbf{Task and settings.} Let $O_t\in\{0,\dots,17\}^{200\times200\times16}$ be the semantic occupancy at time $t$ in the ego frame (0.4\,m voxels, 17 semantic classes, class 17 free, 2\,Hz) and $E_t\in SE(3)$ the world-from-ego pose. Given $O_{t-4:t}$ and $E_{t-4:t}$, a model forecasts $\hat{O}_{t+1:t+6}$ (0.5--3\,s) and relative ego poses $\hat{P}_h$ with respect to $t$. In the \emph{predicted-ego} setting, which we consider deployable, the future poses must be predicted. In the \emph{GT-ego} setting, $P_h=E_t^{-1}E_{t+h}$ is given, which reveals the viewpoint of every target frame.

\textbf{Metrics.} For horizon $h$, $\mathrm{IoU}_c=\mathrm{TP}_c/(\mathrm{TP}_c+\mathrm{FP}_c+\mathrm{FN}_c)$ is accumulated over all windows. mIoU averages the 17 semantic classes, $\mathrm{mIoU}_{\mathrm{dyn}}$ the eight vehicle and pedestrian classes, and IoU measures occupied versus free space, at 1, 2 and 3\,s. For open-loop planning, the L2 error is the distance between predicted and GT ego positions, and the collision rate is the fraction of windows in which the rasterized ego box overlaps rasterized GT agent boxes (Section~\ref{sec:planning-eval}).

\textbf{Base model C0.} We use an OccWorld-style model~\cite{occworld}: a VQ-VAE encodes each frame into a $50\times50$ token map over 512 codes with 128-d embeddings, and a spatio-temporal transformer predicts, for each future step, a distribution over the codebook for every cell together with the ego motion. C0 predicts the planar displacement of each 0.5\,s interval without the GT driving command and propagates heading with the yaw rate of the last two history poses, which gives $\hat{P}_h$. It is initialized from a locally trained OccWorld checkpoint and adapted to this causal ego interface with 6,214 updates and an auxiliary loss on decoded semantics. It reads only past GT occupancy and poses and appends each predicted token map to the context of the next step.

\section{OccCopy: History-Anchored Copy Head}
\label{sec:method}
\subsection{Overview}
\begin{figure*}[t]
\centering
\vspace{-8pt}
\includegraphics[width=0.9\textwidth,trim=10bp 92bp 48bp 72bp,clip]{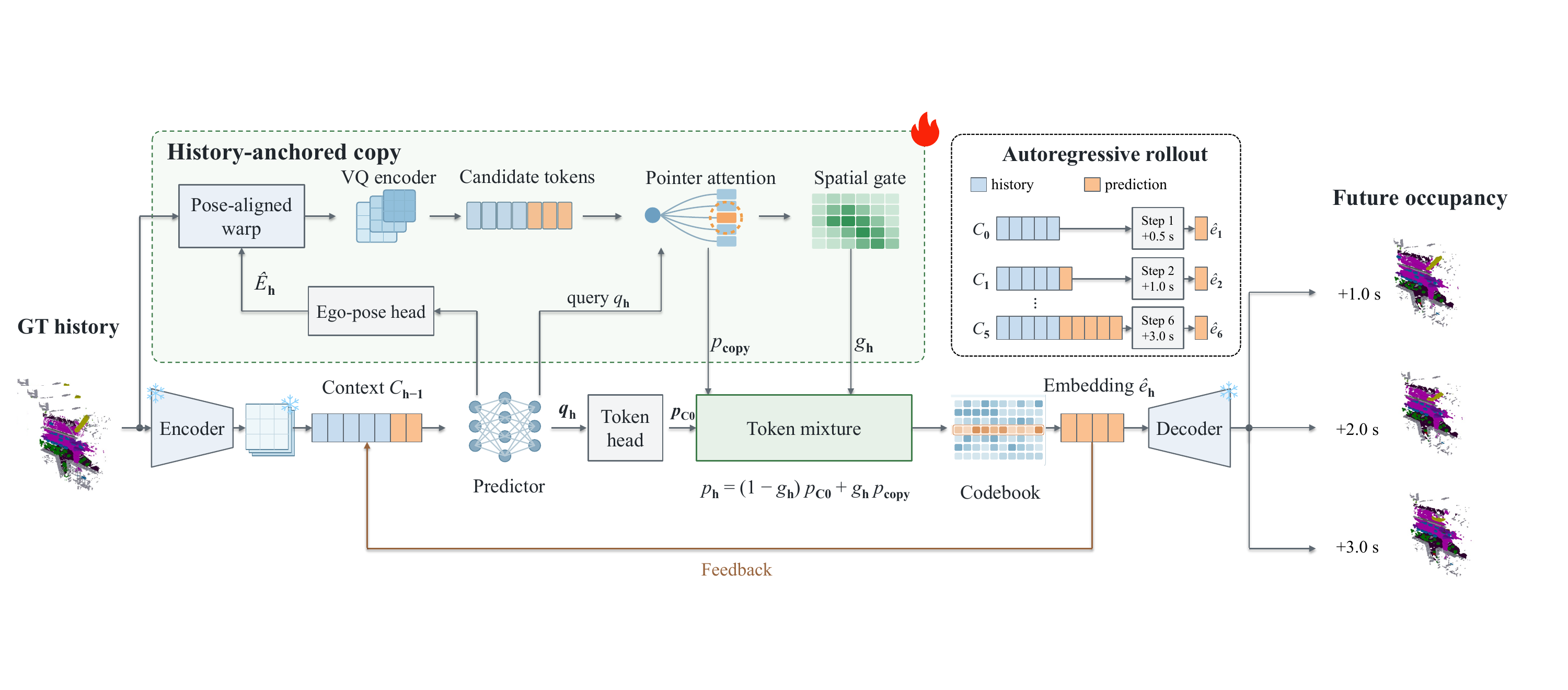}
\caption{Overview of OccCopy on the frozen base model C0. At every step, the copy head (green) mixes the copied and the predicted token distributions, and the mixture token is fed back.}
\label{fig:method}
\vspace{-6pt}
\end{figure*}

OccCopy is a small head attached to a frozen token-based world model, here C0 (Section~\ref{sec:problem}). As shown in Fig.~\ref{fig:method}, at every autoregressive step the head aligns the last observation with the ego pose that the base model predicts, lets every output cell point to a nearby aligned history token, and mixes the resulting copy distribution with the base distribution through a spatial gate. The mixed token is decoded and appended to the context, so the base model continues from the corrected scene; only the head is trained.

\subsection{Pose-Aligned History}
The last observation $O_t$ is seen from the current viewpoint, whereas the forecast at step $h$ is expressed in the ego frame that the vehicle will occupy then. We therefore resample $O_t$ in the frame given by the base model's own pose prediction $\hat{P}_h$,
\begin{equation}
\bar{O}_h=\mathcal{W}\big(O_t,\hat{P}_h\big),
\label{eq:warp}
\end{equation}
where $\mathcal{W}$ takes for each target voxel the nearest source voxel and marks voxels outside the observed grid as free. The frozen VQ encoder turns $\bar{O}_h$ into aligned history tokens and their embeddings. Because the alignment uses $\hat{P}_h$ only, the head never accesses the GT future. Older history frames can be aligned in the same way, but using them did not improve accuracy (Section~\ref{sec:exp}).

\subsection{Pointer and Spatial Gate}
\textbf{Pointer.} Errors of the predicted pose and object motion shift the aligned structure by a few cells, so each output cell attends over the aligned tokens in its $5\times5$ neighbourhood rather than only its own location. The query is the base model's feature of the cell, and the keys combine the token embeddings with candidate metadata such as the distance to the cell and the likelihood of the token under the base model. Summing the attention weights of identical tokens gives a copy distribution $\pK_i$ over the codebook.

\textbf{Spatial gate.} Copying helps where the past is still valid, as for static structure and parked vehicles, and harms where objects have moved or the predicted pose is wrong. A per-cell gate $g_i\in[0,1]$, predicted from the base feature and the confidence of both distributions, decides how much to copy:
\begin{equation}
p_i=(1-g_i)\,\pC_i+g_i\,\pK_i ,
\label{eq:mixture}
\end{equation}
where $\pC_i$ is the token distribution of the base model. The mixture replaces the output of the step, so its arg\,max token is decoded and fed back, and the head can also change later ego predictions. With $g\equiv0$ the model reproduces the base model exactly, so every change can be attributed to the head.

\subsection{Training}
The head is trained with the forecasting loss of the base model, evaluated on the mixture, and two auxiliary terms,
\begin{equation}
\mathcal{L}=\mathcal{L}_{\mathrm{base}}+\lambda_{\mathrm{p}}\,\mathcal{L}_{\mathrm{ptr}}+\lambda_{\mathrm{g}}\,\mathcal{L}_{\mathrm{gate}} .
\label{eq:loss}
\end{equation}
$\mathcal{L}_{\mathrm{ptr}}$ raises the attention on candidates whose token equals the GT token, and $\mathcal{L}_{\mathrm{gate}}$ is a binary cross-entropy whose target marks the cells where the copy assigns the GT token a higher probability than the base model. Without these terms, the attention stays nearly uniform and the gate closes (Section~\ref{sec:exp}).

\subsection{Feature-Level Variant}
World models that predict continuous latents, such as I$^2$-World~\cite{i2world}, offer no token distribution to mix with. For these, OccCopy-F, listed as Ours-Feature in the tables, re-encodes the aligned history with the model's own tokenizer into a copy latent $\mathbf{z}^{\mathrm{c}}_h$ and replaces the predicted latent cell by cell before decoding and feedback,
\begin{equation}
\mathbf{z}_h=(1-g)\,\mathbf{z}^{\mathrm{base}}_h+g\,\mathbf{z}^{\mathrm{c}}_h .
\label{eq:feature}
\end{equation}
The gate is trained with the voxel cross-entropy of the decoded latent and a target that marks the cells where $\mathbf{z}^{\mathrm{c}}_h$ is closer than $\mathbf{z}^{\mathrm{base}}_h$ to the latent of the GT future frame.

\section{What Ego Motion Explains}
\label{sec:analysis}
\textbf{Pose-copy baseline.} We forecast $\hat{O}_{t+h}=\mathcal{W}(O_t,P_h)$ with \eqref{eq:warp}, i.e., we translate the last observed frame with a given pose $P_h$, and vary the pose source (Table~\ref{tab:ladder}, Fig.~\ref{fig:ladder}). Without motion compensation, the baseline reproduces the published Copy\&Paste result~\cite{occworld} (11.32 vs.\ 11.33 mIoU); every better pose raises the score, up to 39.20 mIoU and 52.63 IoU with the GT future pose. GT-ego methods, however, receive different pose information: according to their papers, DOME and COME are conditioned on planar waypoints with heading ($x$, $y$, yaw), whereas I$^2$-World (official code) and GAST receive the full relative pose. The planar GT-pose copy gives 33.66 mIoU, above DOME~\cite{dome} (27.10) and 0.57 below COME (34.23). The full-pose copy is within 0.53 of I$^2$-World (39.73), above it at 3\,s (34.19 vs.\ 32.98), and 8.20 below GAST (Table~\ref{tab:main}). The 5.54 points between the planar and the full pose stem mostly from roll and pitch, as adding the height offset recovers only 0.28; their mean magnitude is 0.3--0.6$^\circ$, but half a degree displaces a point 40\,m away by 0.35\,m, almost one voxel. With C0's own pose, the copy reaches 17.56, on par with C0 (17.49). Copying in token space loses about seven points against copying voxels (32.41 vs.\ 39.20), while the VQ reconstruction of the GT future (64.45) remains far above both, so the tokenizer's capacity does not limit current forecasts.

\begin{table}[t]
\centering
\caption{Training-free copy of the last frame with different ego poses (avg.\ over 1/2/3\,s).}
\label{tab:ladder}
\begin{tabular}{lcc}
\toprule
Pose source & mIoU & IoU\\
\midrule
\multicolumn{3}{l}{\emph{Predicted ego}}\\
Copy\&Paste & 11.32 & 20.51\\
Constant velocity & 15.06 & 22.43\\
C0 pose & 17.56 & 26.02\\
C0 pose, registered & 17.91 & 26.30\\
\midrule
\multicolumn{3}{l}{\emph{GT future ego}}\\
Planar ($x$, $y$, yaw) & 33.66 & 42.57\\
Planar + height & 33.94 & 44.09\\
Full & 39.20 & 52.63\\
Full, token space & 32.41 & 42.53\\
VQ reconstruction of GT & 64.45 & 61.17\\
\bottomrule
\end{tabular}
\end{table}

\begin{figure}[t]
\centering
\includegraphics[width=0.8\linewidth]{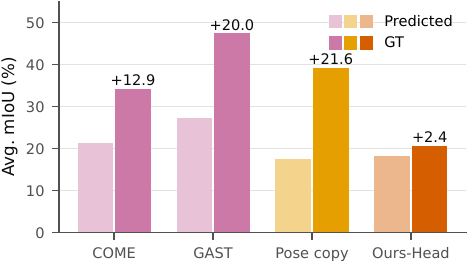}
\caption{mIoU (avg.\ over 1, 2 and 3\,s) with predicted and GT future ego trajectories. Numbers: gain with GT ego. Literature values from~\cite{come,gast}.}
\label{fig:drop}
\end{figure}

\textbf{Methods lose 13--22 points without the GT trajectory.} COME and GAST drop by 12.94 and 20.02 mIoU when the trajectory must be predicted, and the pose-copy baseline by 21.64 (Fig.~\ref{fig:drop}). Our copy head gains only 2.44 when aligned with the GT pose (20.63 vs.\ 18.20). Its gate, trained with predicted poses, opens by about the same amount (mean 0.15 at 1\,s) whether the alignment is exact or not.

\textbf{Is the copy strong because of how labels are built?} Occ3D labels aggregate points over the whole sequence~\cite{occ3d}, so the label at $t$ can contain structure that the five input frames never observed; as the LiDAR mask is also accumulated, only the camera mask tests per-frame observability. 76.7\% of the occupied voxels at $t$ are seen by a camera in at least one input frame. Table~\ref{tab:labels} re-runs the GT-pose copy after setting voxels that fail an observability test to free. The sequence-level masks change the score by less than 0.6 points, and keeping only camera-seen voxels yields 31.77 mIoU; for context, COME~\cite{come} reports 31.76 for UniScene-Fore with two occupancy frames, boxes, maps and the GT ego trajectory. Scoring only camera-visible target voxels preserves the ordering of all rows. The copy score thus lies between 31.77 and 39.20 depending on how observability is defined; whether label aggregation leaks future information into it cannot be decided without per-frame LiDAR ray casting.

\begin{table}[t]
\centering
\caption{GT-pose copy after setting unobserved voxels of the last frame to free (mIoU).}
\label{tab:labels}
\begin{tabular}{lcc}
\toprule
 & \multicolumn{2}{c}{Scored voxels}\\
Voxels kept & All & Camera-visible\\
\midrule
All & 39.20 & 46.26\\
Visible at $t$ & 38.67 & 45.90\\
Visible in an input frame & 38.90 & 46.15\\
Camera-visible in an input frame & 31.77 & 42.67\\
\bottomrule
\end{tabular}
\end{table}

\subsection{Open-Loop Planning Evaluation}
\label{sec:planning-eval}
We score all models that we run with the same $t_0$-aligned trajectory of the LiDAR reference point (0.5--3\,s) and the same GT agent boxes, and identify two issues in the public evaluation. First, the public OccWorld evaluation~\cite{occworld} sums the per-frame displacements of 0.5--3.5\,s without rotation and compares them with the GT displacements of the same intervals, while the model receives the GT driving command and the GT displacement of the first 0.5\,s.\footnote{Commit \texttt{1ee7f77} of the official repository: \texttt{dataset/dataset.py} defines the pose input of each frame as its own first future displacement, the evaluation configuration uses frames 5--10 as targets, and \texttt{autoreg\_for\_stp3\_metric} selects the predicted mode with the GT command before accumulating.} We keep these inputs for the OccWorld checkpoint but score all trajectories $t_0$-aligned. Second, the upstream box-collision test rasterizes the ego box by integer truncation, so the box of an ego vehicle that has not moved lies exactly on a cell boundary: shifting the GT trajectory by 1\,mm to the left yields collision rates of 0.47/0.52/0.59\% at 1/2/3\,s, whereas a rasterization consistent with the agent boxes gives zero, which we therefore use.

\section{Experiments}
\label{sec:exp}
\textbf{Setup.} We use the official nuScenes splits with Occ3D labels and evaluate on the 4,219 validation windows of the official OccWorld evaluation (5 history and 6 future frames). For our local OccWorld checkpoint, which is not verified to be identical to the authors' release, the official evaluation code gives 17.00 mIoU (paper: 17.14). The copy head is trained on 1,200 training windows for 300 AdamW updates (4-window accumulation, learning rate $10^{-3}$, weight decay 0.01, gradient clipping 5; 53\,min on one A100). The pointer uses 64-dimensional queries and keys, the loss weights are $\lambda_{\mathrm{p}}=1$ and $\lambda_{\mathrm{g}}=0.5$, and the gate bias is initialized to $-4$ so that training starts close to C0.

\begin{table*}[t]
\centering
\caption{Occupancy forecasting on Occ3D-nuScenes validation. Both local OccWorld variants receive the GT command and first-interval motion.}
\label{tab:main}
\setlength{\tabcolsep}{9pt}
\begin{tabular}{l|cccc|cccc}
\toprule
\multirow{2}{*}{Method} & \multicolumn{4}{c|}{mIoU (\%) $\uparrow$} & \multicolumn{4}{c}{IoU (\%) $\uparrow$}\\
 & 1\,s & 2\,s & 3\,s & Avg. & 1\,s & 2\,s & 3\,s & Avg.\\
\midrule
\multicolumn{9}{l}{\emph{Predicted future ego}}\\
OccWorld-O~\cite{occworld} & 25.78 & 15.14 & 10.51 & 17.14 & 34.63 & 25.07 & 20.18 & 26.63\\
OccLLaMA-O~\cite{occllama} & 25.05 & 19.49 & 15.26 & 19.93 & 34.56 & 28.53 & 24.41 & 29.17\\
COME~\cite{come} & 30.57 & 19.91 & 13.38 & 21.29 & 36.96 & 28.26 & 21.86 & 29.03\\
DFIT-OccWorld-O~\cite{dfit} & 31.68 & 21.29 & 15.18 & 22.71 & 40.28 & 31.24 & 25.29 & 32.27\\
GAST~\cite{gast} & 38.60 & 24.79 & 18.54 & 27.38 & 44.69 & 34.21 & 28.85 & 35.90\\
\midrule
\multicolumn{9}{l}{\emph{Predicted future ego, evaluated by us}}\\
OccWorld (local) & 25.60 & 14.98 & 10.43 & 17.00 & 34.13 & 24.93 & 20.27 & 26.45\\
OccWorld (local) + Ours-Head (5 frames) & 26.13 & 15.35 & 10.66 & 17.38 & 34.67 & 25.28 & 20.49 & 26.82\\
C0 & 25.79 & 15.55 & 11.14 & 17.49 & 34.43 & 25.63 & 21.41 & 27.16\\
Ours-Paste & 27.71 & 16.25 & 11.45 & 18.47 & 38.12 & \textbf{27.05} & \textbf{22.11} & \textbf{29.10}\\
\textbf{Ours-Head} & 26.59 & 16.31 & 11.70 & 18.20 & 35.08 & 25.99 & 21.36 & 27.48\\
\textbf{Ours-Full} & \textbf{28.14} & \textbf{16.74} & \textbf{11.84} & \textbf{18.90} & \textbf{38.17} & 26.97 & 21.83 & 28.99\\
\midrule
\multicolumn{9}{l}{\emph{GT future ego}}\\
DOME-O~\cite{dome} & 35.11 & 25.89 & 20.29 & 27.10 & 43.99 & 35.36 & 29.74 & 36.36\\
COME~\cite{come} & 42.75 & 32.97 & 26.98 & 34.23 & 50.57 & 43.47 & 38.36 & 44.13\\
I$^2$-World-O~\cite{i2world} & 47.62 & 38.58 & 32.98 & 39.73 & 54.29 & 49.43 & 45.69 & 49.80\\
GAST~\cite{gast} & 55.54 & 46.33 & 40.18 & 47.40 & 60.77 & 55.97 & 51.96 & 56.24\\
\midrule
\multicolumn{9}{l}{\emph{GT future ego, evaluated by us}}\\
I$^2$-World & 47.64 & 38.56 & 32.87 & 39.69 & 54.27 & 49.37 & 45.57 & 49.74\\
\textbf{I$^2$-World + Ours-Feature} & \textbf{48.68} & \textbf{40.06} & \textbf{34.90} & \textbf{41.21} & 54.84 & 50.39 & 47.22 & 50.81\\
Pose copy, planar pose & 40.93 & 32.43 & 27.62 & 33.66 & 50.30 & 41.36 & 36.04 & 42.57\\
Pose copy, full pose & 45.17 & 38.23 & 34.19 & 39.20 & \textbf{57.42} & \textbf{52.07} & \textbf{48.41} & \textbf{52.63}\\
\bottomrule
\end{tabular}
\end{table*}

\begin{figure*}[t]
\centering
\includegraphics[width=0.68\textwidth]{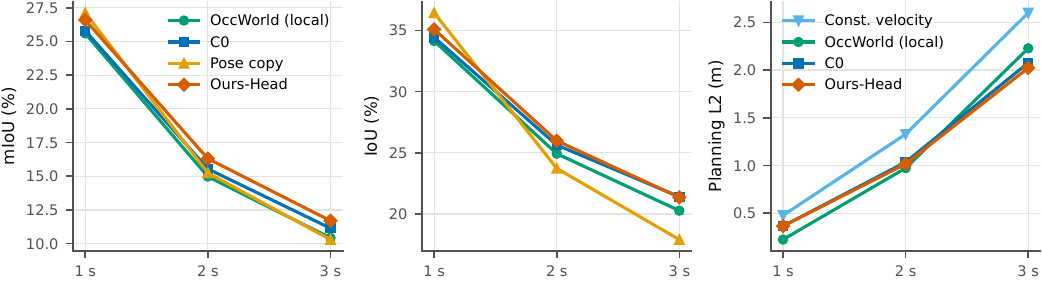}
\CLASSOPTIONconferencetrue
\caption{Accuracy and planning error over the forecasting horizon (predicted ego).}
\label{fig:horizon}
\end{figure*}

\begin{figure}[!tb]
\centering
\includegraphics[width=0.64\linewidth]{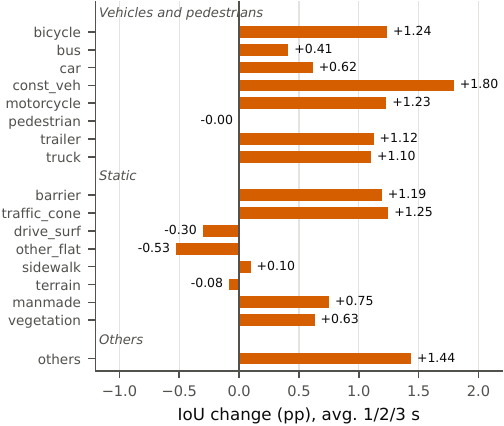}
\caption{Per-class IoU change of OccCopy over C0 (predicted ego).}
\label{fig:extra}
\end{figure}

\textbf{Main results.} We report three variants on C0: Ours-Head is the copy head (OccCopy), Ours-Paste the training-free static paste described below, and Ours-Full their combination. Under predicted ego motion (Table~\ref{tab:main}), the copy head improves C0 by 0.70 points in mIoU (0.94 for vehicles and pedestrians, 0.38 for static classes) and by 0.32 in IoU. The largest per-class gains are on construction vehicles, others and traffic cones, with small losses on drivable surface and other flat ground (Fig.~\ref{fig:extra}). OccLLaMA-O, COME, DFIT-OccWorld-O and GAST report higher mIoU than Ours-Full; the token-level head needs a token distribution, which continuous-latent models such as COME and DOME do not provide, so for these we evaluate the feature-level variant on I$^2$-World below. Over the horizon (Fig.~\ref{fig:horizon}), the training-free pose copy is best at 1\,s but has the lowest IoU at 3\,s, whereas the copy head keeps the long-horizon accuracy of C0. On voxels visible in the target frame's camera mask (62.4\% of occupied voxels), the head also improves C0 by 0.80 mIoU.

\begin{table}[t]
\centering
\caption{Open-loop planning ($t_0$-aligned). OccWorld receives the GT command and first-interval motion.}
\label{tab:planning}
\setlength{\tabcolsep}{3.2pt}
\begin{tabular}{lcccc|cccc}
\toprule
 & \multicolumn{4}{c|}{L2 (m) $\downarrow$} & \multicolumn{4}{c}{Collision (\%) $\downarrow$}\\
Trajectory & 1\,s & 2\,s & 3\,s & Avg. & 1\,s & 2\,s & 3\,s & Avg.\\
\midrule
Constant velocity & 0.48 & 1.33 & 2.60 & 1.47 & 0.02 & 0.85 & 3.48 & 1.45\\
OccWorld & 0.22 & 0.97 & 2.23 & 1.14 & 0.02 & 0.36 & 1.64 & 0.67\\
C0 & 0.36 & 1.03 & 2.08 & 1.16 & 0.05 & 0.66 & 2.20 & 0.97\\
Ours-Head & 0.36 & 1.02 & 2.02 & 1.13 & 0.05 & 0.62 & 2.11 & 0.92\\
\bottomrule
\end{tabular}
\end{table}

\begin{table}[!tb]
\centering
\caption{Training-free fusion rules (predicted ego). $\Delta$: difference to Ours-Head.}
\label{tab:fusion}
\setlength{\tabcolsep}{4pt}
\begin{tabular}{lccc}
\toprule
Method & mIoU & $\Delta$ mIoU & $\mathrm{mIoU}_{\mathrm{dyn}}$\\
\midrule
C0 & 17.49 & $-0.70$ & 13.95\\
F1 & 17.94 & $-0.26$ & 13.62\\
F2 & 17.87 & $-0.32$ & 14.31\\
F3 & 18.06 & $-0.14$ & 13.98\\
F4 (Ours-Paste) & 18.47 & $+0.27$ & 14.06\\
\midrule
Ours-Head & 18.20 & -- & 14.89\\
Ours-Full & \textbf{18.90} & $+0.70$ & \textbf{14.99}\\
\bottomrule
\end{tabular}
\end{table}

\textbf{Training-free fusion baselines.} To test whether the gate has to be learned, we fuse C0's voxel forecast with the pose copy (C0's own pose) by fixed rules, without feedback (Table~\ref{tab:fusion}). F1 uses the copy at 1\,s and C0 at 2 and 3\,s. F2 copies where the normalized entropy of C0's token distribution is at most 0.3, with direction and threshold chosen on training windows. F3 and F4 paste the copied voxel wherever it carries one of the six ground and background classes (F3) or any class other than the eight vehicle and pedestrian classes (F4, \emph{static paste}, i.e., Ours-Paste). F1 and F2 score below the learned head in mIoU and on vehicles and pedestrians. Static paste reaches 18.47 mIoU and 29.10 IoU, 0.27 mIoU above the head, without changing the ego forecast; the head thus fails the criterion we had fixed beforehand, namely to beat the best rule. The rule is better on static classes (+1.27), as it copies voxels and so avoids the tokenizer, which costs about seven points in the GT-pose analysis (Table~\ref{tab:ladder}); the head remains better on vehicles and pedestrians (+0.83), which the rule leaves to C0. The two are complementary: pasting onto the head's forecast with its own pose (Ours-Full) gives 18.90 mIoU, 1.41 above C0 and 0.43 above Ours-Paste, and 0.93 more than Ours-Paste on vehicles and pedestrians.

\textbf{Planning.} Feeding back copied tokens also changes the ego forecast (Table~\ref{tab:planning}): the head reduces C0's average L2 by 2.4\,cm and its collision rate from 0.97\% to 0.92\%. The local OccWorld checkpoint, which receives the GT command and first-interval motion, has a similar average L2 (1.14 vs.\ 1.13\,m) and a lower collision rate. With the upstream rasterization, the 1\,s collision rate of C0 and ours would rise from 0.05\% to 0.69\% because of near-stationary windows.

\begin{table}[!tb]
\centering
\caption{Ablations (predicted ego). $\Delta$: difference to Ours-Head.}
\label{tab:ablation}
\setlength{\tabcolsep}{4pt}
\begin{tabular}{lccc}
\toprule
Variant & mIoU & $\Delta$ mIoU & $\mathrm{mIoU}_{\mathrm{dyn}}$\\
\midrule
\textbf{Ours-Head} & \textbf{18.20} & -- & \textbf{14.89}\\
\midrule
A1 & 17.52 & $-0.68$ & 13.99\\
A2 & 17.93 & $-0.27$ & 14.60\\
A3 & 17.73 & $-0.46$ & 14.43\\
A4 & 18.16 & $-0.04$ & 14.71\\
A5 & 18.16 & $-0.04$ & 14.84\\
A6 & 18.13 & $-0.07$ & 14.77\\
A7 & 16.69 & $-1.51$ & 13.59\\
A8 & 17.76 & $-0.44$ & 14.17\\
\bottomrule
\end{tabular}
\end{table}

\begin{figure*}[!tb]
\centering
\includegraphics[width=0.72\textwidth]{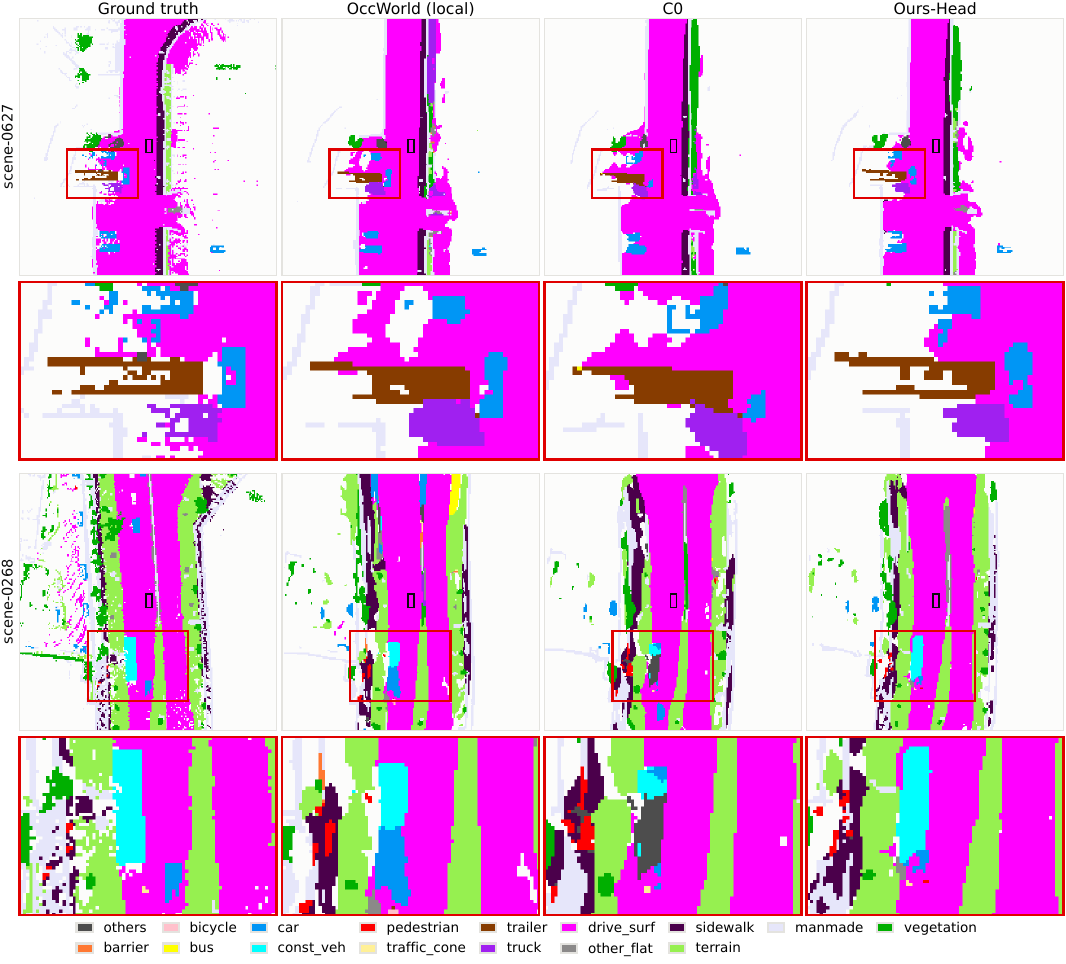}
\caption{Bird's-eye view at 3\,s ($80\times80$\,m) of the two windows with the largest vehicle gain of OccCopy over C0. Red boxes are enlarged below each panel.}
\label{fig:qual}
\end{figure*}

\textbf{Ablations.} Table~\ref{tab:ablation} isolates the design choices. Without pointer and gate supervision (A1, five frames), the attention stays close to uniform, the gate nearly closed (mean 0.006--0.008) and mIoU close to C0. Replacing the spatial gate by its spatial mean (A2, $-0.27$) or a constant (A3, $-0.46$) hurts, so \emph{where} to copy matters. Restricting candidates to the same cell (A4) barely changes mIoU but lowers $\mathrm{mIoU}_{\mathrm{dyn}}$ by 0.18 and IoU by 0.13. The last three (A5) or five frames (A6) yield slightly lower mIoU, and the last frame alone needs only one warp and encoding per step; we had fixed five frames before these ablations and chose the last frame afterwards on validation data. With the history of an unrelated window from another log (A7), accuracy falls 1.51 below the head and 0.80 below C0, so the head uses the actual history, although its gate opens only somewhat less (mean 0.126 vs.\ 0.151 at 1\,s). A feature-level history reader (A8) with four times more parameters and the same frozen base, budget and learning rate gains only 0.26 over C0. With the five-frame head, registering C0's forecast to the history map reduced the pose error by about 10\% but left the result unchanged (18.06 and 18.12), and alignment-reliability features for the gate did not help (17.74).

\begin{figure*}[!tb]
\centering
\includegraphics[width=0.82\textwidth]{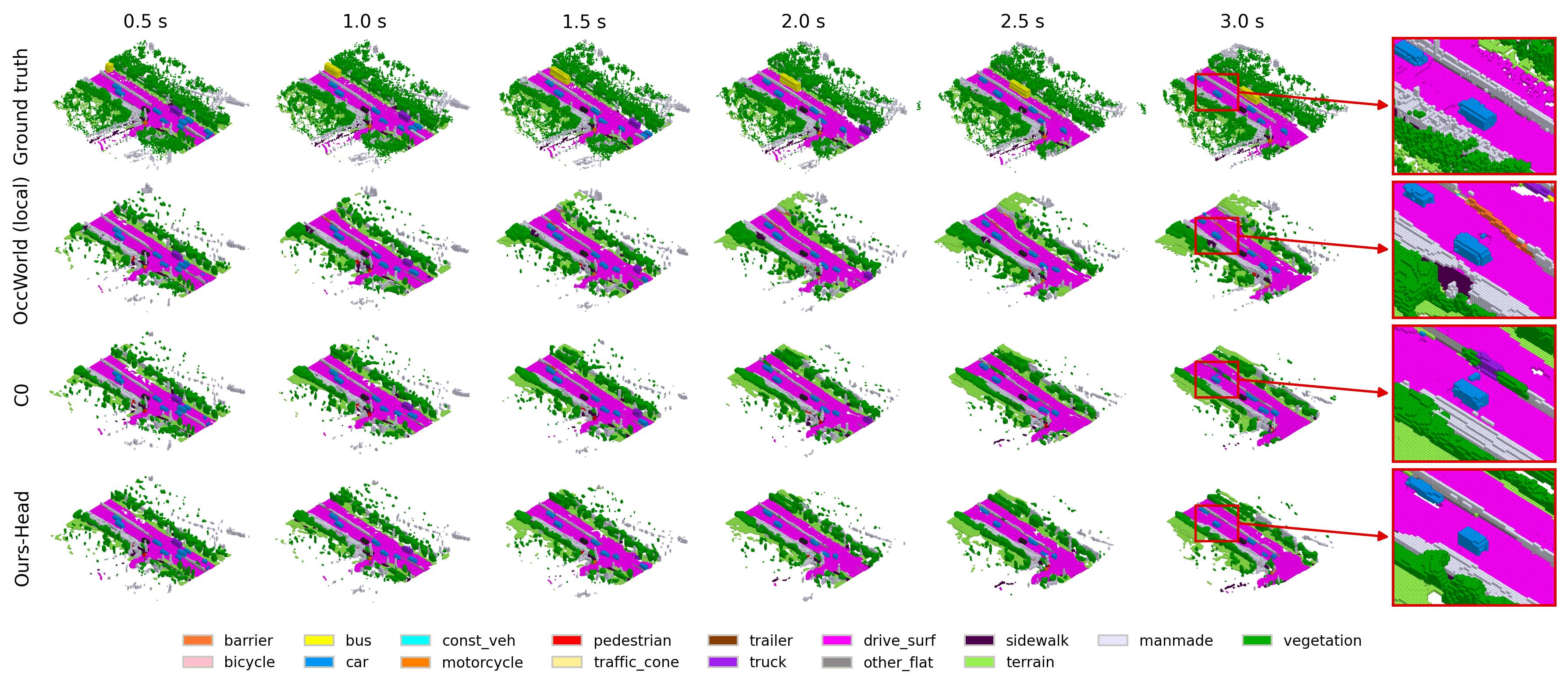}
\caption{Forecasts for scene-0798 from 0.5 to 3\,s (predicted ego). The red box at 3\,s is enlarged on the right.}
\label{fig:render3d}
\end{figure*}

\textbf{Transfer to OccWorld.} We also train the five-frame head, with the same windows, budget and learning rate, on the frozen local OccWorld checkpoint with its native interface (GT driving command and GT first-interval displacement). It raises OccWorld from 17.00 to 17.38 mIoU and IoU by 0.37 points, with gains at every horizon (Table~\ref{tab:main}). This objective omits C0's auxiliary terms, so the smaller gain than on C0 cannot be attributed to the base alone. Even with these privileged inputs, OccWorld with the head (17.38) stays below the causal C0 (17.49).

\textbf{Transfer to a continuous-latent model.} I$^2$-World~\cite{i2world} predicts continuous scene latents and receives the GT future ego motion. We attach OccCopy-F~\eqref{eq:feature} to the frozen official weights, align the history with the same GT pose, and train the gate with the budget used on C0 (300 updates, 1,200 windows from 150 training scenes). Our evaluation reproduces the published 39.73 mIoU on I$^2$-World's own 4,519 windows and gives 39.69 on our 4,219 windows; OccCopy-F raises mIoU to 41.21 and IoU from 49.74 to 50.81 (Table~\ref{tab:main}). As on C0, the pose-aligned last observation is a sufficient source: the variant we specified first added a $5\times5$ pointer that averages neighbouring copy latents and reached only 40.53. Removing the pointer was an ablation, so the reported variant was chosen after seeing validation results; it is 0.68 above the pointer variant. On I$^2$-World's own windows, the averaged latent decodes to 0.99 mIoU below the aligned latent, and a pointer that copies only its top candidate scores 0.05 below the pointer-free variant. With the history of an unrelated scene, the pointer variant falls to 20.13. Decoding the copy latent alone gives 36.54, below the voxel-level GT-pose copy (39.20), so the tokenizer again loses part of what copying offers.

\textbf{Efficiency.} Table~\ref{tab:cost} lists the inference cost of a six-step (3\,s) forecast on one A100 GPU (batch size 1; median over 60 windows after five warm-up windows; data loading excluded). All models run with deterministic kernels, without TF32 and without speed optimization, so the absolute numbers are not comparable with speeds reported elsewhere; the relevant quantity is the overhead on the same base. The copy head adds 23,522 parameters (0.03\% of C0) and 72\,ms (+11\%), mostly for warping and re-encoding the last observed frame at every step; the static paste adds 5\,ms. With five history frames, the head would take 877\,ms (+38\%). On I$^2$-World, OccCopy-F adds 6,689 parameters but nearly triples the latency (103 to 283\,ms), because the tokenizer re-encodes the warped history at every step.

\begin{table}[!tb]
\centering
\caption{Inference cost of a six-step (3\,s) forecast on one A100 GPU (batch size 1). FPS: complete forecasts per second.}
\label{tab:cost}
\setlength{\tabcolsep}{5pt}
\begin{tabular}{lccc}
\toprule
Method & Latency (ms) & FPS & mIoU\\
\midrule
\multicolumn{4}{l}{\emph{Predicted future ego}}\\
OccWorld (local) & 563 & 1.78 & 17.00\\
C0 & 631 & 1.58 & 17.49\\
Ours-Paste & 636 & 1.57 & 18.47\\
Ours-Head & 704 & 1.42 & 18.20\\
\textbf{Ours-Full} & 708 & 1.41 & 18.90\\
\midrule
\multicolumn{4}{l}{\emph{GT future ego}}\\
I$^2$-World & 103 & 9.74 & 39.69\\
\textbf{I$^2$-World + Ours-Feature} & 283 & 3.54 & 41.21\\
\bottomrule
\end{tabular}
\end{table}

\textbf{Qualitative results.} Fig.~\ref{fig:qual} shows the two windows with the largest vehicle gains, selected by a rule fixed before inspection. In the first row, the ego vehicle drives 7.0\,m in the first second past parked cars, a trailer and trucks, which the head predicts with sharper boundaries: car, trailer and truck IoU at 3\,s rise from 20, 8 and 17 to 44, 42 and 45, and vehicle voxels predicted on GT free space more than halve (2,372 vs.\ 1,035). In the second row, the head keeps the construction vehicle next to the ego vehicle, which C0 largely loses at 3\,s (IoU 11 vs.\ 47). In the window with the largest loss (scene-0565, not shown), the ego vehicle drives 6.0\,m in the first second, both models misplace it by 1.8\,m at 3\,s, and the head lowers truck IoU from 41 to 29. Fig.~\ref{fig:render3d} shows the 0.5--3\,s rollout of scene-0798, chosen by inspection among the 40 windows with the largest moving vehicles (one per scene). At 3\,s, C0 and OccWorld add spurious objects around the car that drives ahead of the ego vehicle in the same lane (red box), whereas the copy head forecasts the car alone; the vehicle and pedestrian IoU within 2.4\,m of this car is 45.2 for the head against 32.3 for C0 and 23.9 for OccWorld. The head has the highest IoU and mIoU of the three models at five of the six steps (20.0/11.9 at 3\,s against 19.4/8.9 and 18.0/6.7). Moving objects are, however, not where the head helps most: among these 40 windows, it is the most accurate model around moving objects at 3\,s in 10 and less accurate than the better baseline in 23.

\section{Discussion}
\label{sec:discussion}
\textbf{Why output-level copying.} The design followed a diagnosis on an earlier pool of 2,599 validation windows with the same base model (numbers not comparable to Table~\ref{tab:main}). Relative to a control with mismatched history, an oracle that keeps the output of a feature-level history reader only where it yields the GT token gains only +0.33 mIoU, whereas an open-loop oracle that takes a same-cell pose-aligned history token whenever it equals the GT token gains +4.27. The history thus holds useful tokens that feature-level reading does not extract.

\textbf{What to copy, and where.} On C0, frames older than the last one do not help; on I$^2$-World, the aligned latent alone is the best source; and for static structure, pasting voxels of the aligned last frame beats the learned head. The pose-aligned last observation is thus the information to reuse, and the remaining question is where to trust it: a fixed class rule suffices for static structure and also avoids the tokenizer, whereas the learned gate and the neighbourhood search add vehicles and pedestrians (restricting the search to the same cell costs 0.18 on these classes).

\textbf{The ego pose is the main bottleneck.} The pose ladder and the failure case show that the predicted ego pose bounds both the training-free copy and the copy head. About a quarter of the gap between the GT-pose and predicted-pose copies (5.54 of 21.64 mIoU) stems from height, roll and pitch, which a planar ego prediction cannot represent. Better ego-motion estimates, e.g., from odometry or the planner's intended trajectory, are therefore a direct lever on forecasting, and the gate should know when the pose is unreliable.

\textbf{Recommendations.} We suggest (1) reporting the predicted-ego setting as the primary benchmark, (2) accompanying GT-ego results with the GT-pose copy baseline, and (3) stating the trajectory alignment and collision rasterization of planning metrics, since a collision metric that depends on millimetre-level offsets can change safety conclusions.

\textbf{Limitations.} The gain of the learned head is modest: Ours-Paste alone is more accurate in mIoU, and the head's own contribution lies in vehicles and pedestrians. Both are bounded by the predicted ego pose, and the gate does not recognise unrelated history. The last-frame configuration, the fusion rules and their combination with the head were chosen after seeing validation results, and the validation set was used during development because nuScenes provides no public occupancy test labels; the rest of the head's design was fixed before its evaluation, although the overall line of work was not. The token-level head applies to token-based models only, and its feature-level variant was tested on one continuous-latent model under GT ego motion and nearly triples the latency. All models read GT past occupancy, so with camera input, perception errors would enter the copied history. The OccWorld transfer uses the five-frame head on a local reproduction of OccWorld, and the pose information of the GT-ego methods is taken from their papers (and from the official code for I$^2$-World). Open-loop metrics do not capture closed-loop behaviour, and whether Occ3D's sequence-level label aggregation inflates the copy score remains open.

\FloatBarrier
\begin{samepage}
\section{Conclusion}
\label{sec:conclusion}
OccCopy lets a token-based occupancy world model reuse what it has already observed under its own prediction of where it will be, and improves forecasting under a predicted ego trajectory, mainly on vehicles and other small objects. A training-free paste of static voxels complements it, and a feature-level variant transfers to a continuous-latent model under GT ego motion. Translating the last observation with the GT future pose rivals GT-ego results of methods that receive the same pose information, and the predicted ego pose emerges as the main bottleneck of both. We hope that predicted-ego reporting, the pose-copy baseline and explicit planning conventions will make progress in occupancy world models for automated vehicles easier to read. Future work will combine the copy head with camera-based occupancy, more accurate ego-motion estimates and closed-loop evaluation.
\end{samepage}

\bibliographystyle{IEEEtran}
\bibliography{refs}

\begin{IEEEbiography}[{\includegraphics[width=1in,height=1.25in,clip,keepaspectratio]{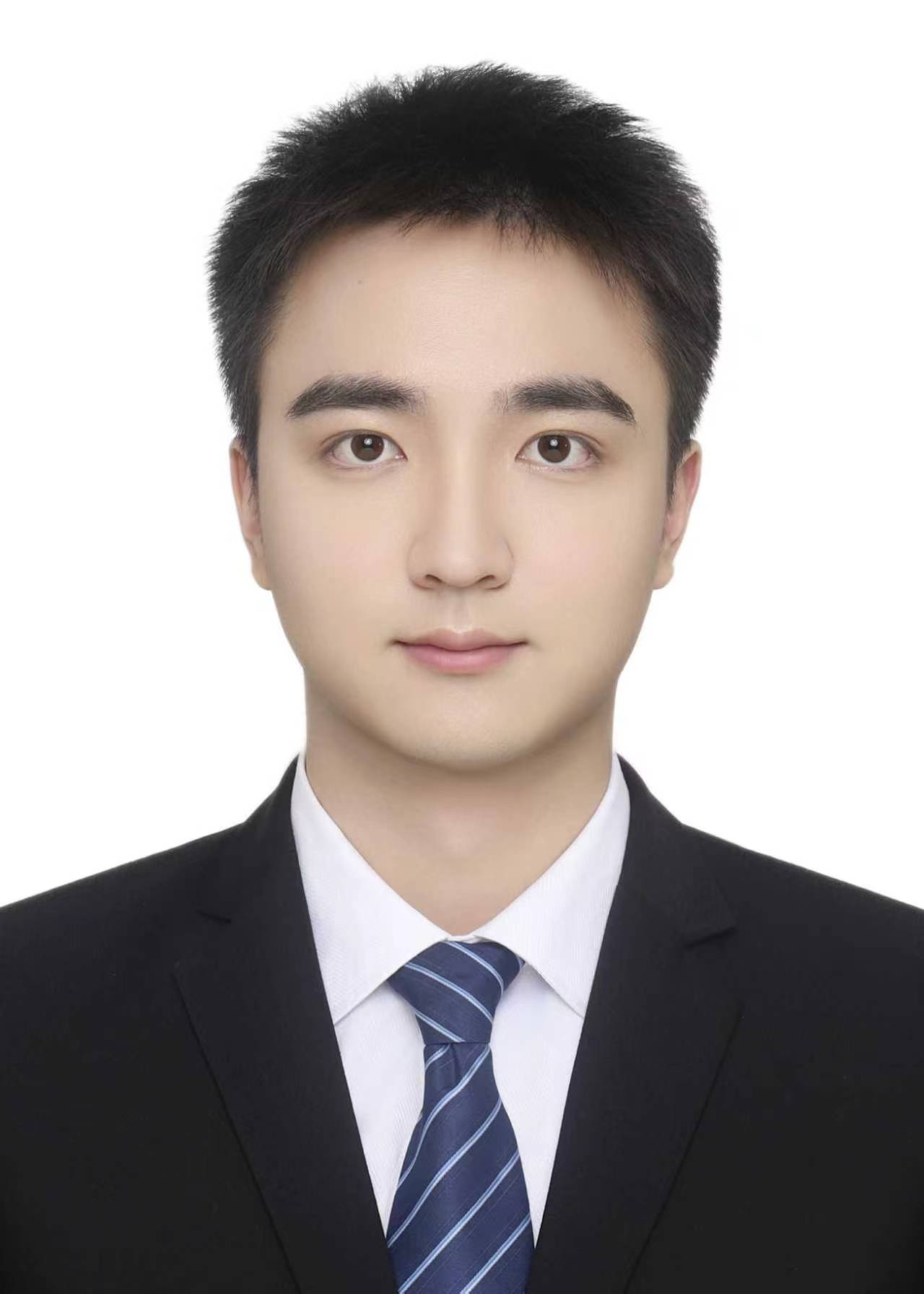}}]{Han Huang} is currently pursuing the M.S. degree in electronic information with the College of Electronic and Information Engineering, Tongji University, Shanghai, China. He received the B.S. degree in transportation engineering from Central South University, Changsha, China, in 2025. His current research interests include autonomous driving, world models, and intelligent transportation systems.
\end{IEEEbiography}

\begin{IEEEbiography}[{\includegraphics[width=1in,height=1.25in,clip,keepaspectratio]{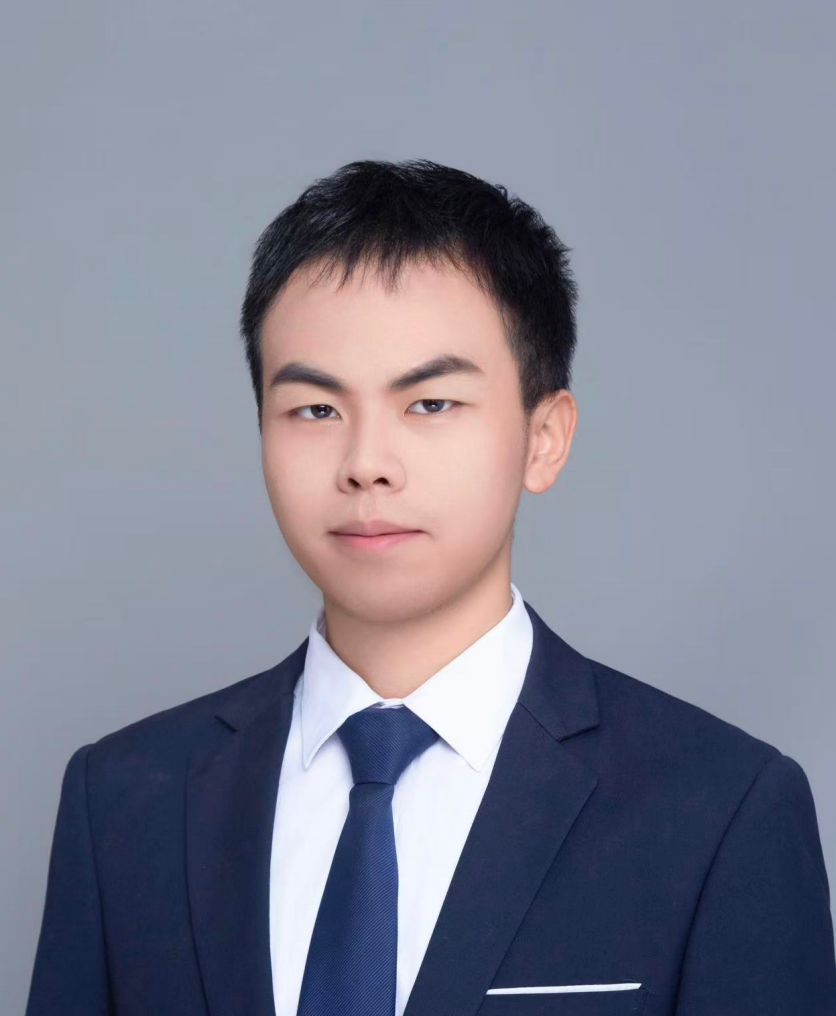}}]{Dingkang Yang} received the B.E. degree (with honors) in communication engineering from the joint training program of Yunnan University and the Chinese People's Armed Police (PAP), Kunming, China, in 2020, and the Ph.D. degree in computer science from Fudan University, Shanghai, China, in 2025. He is currently a Postdoctoral Fellow with MMLab, the Chinese University of Hong Kong, and the CTO of Fysics AI. He was previously a Principal Researcher with ByteDance. His research interests include multimodal learning, generative AI, and embodied AI.
\end{IEEEbiography}

\begin{IEEEbiography}[{\includegraphics[width=1in,height=1.25in,clip,keepaspectratio]{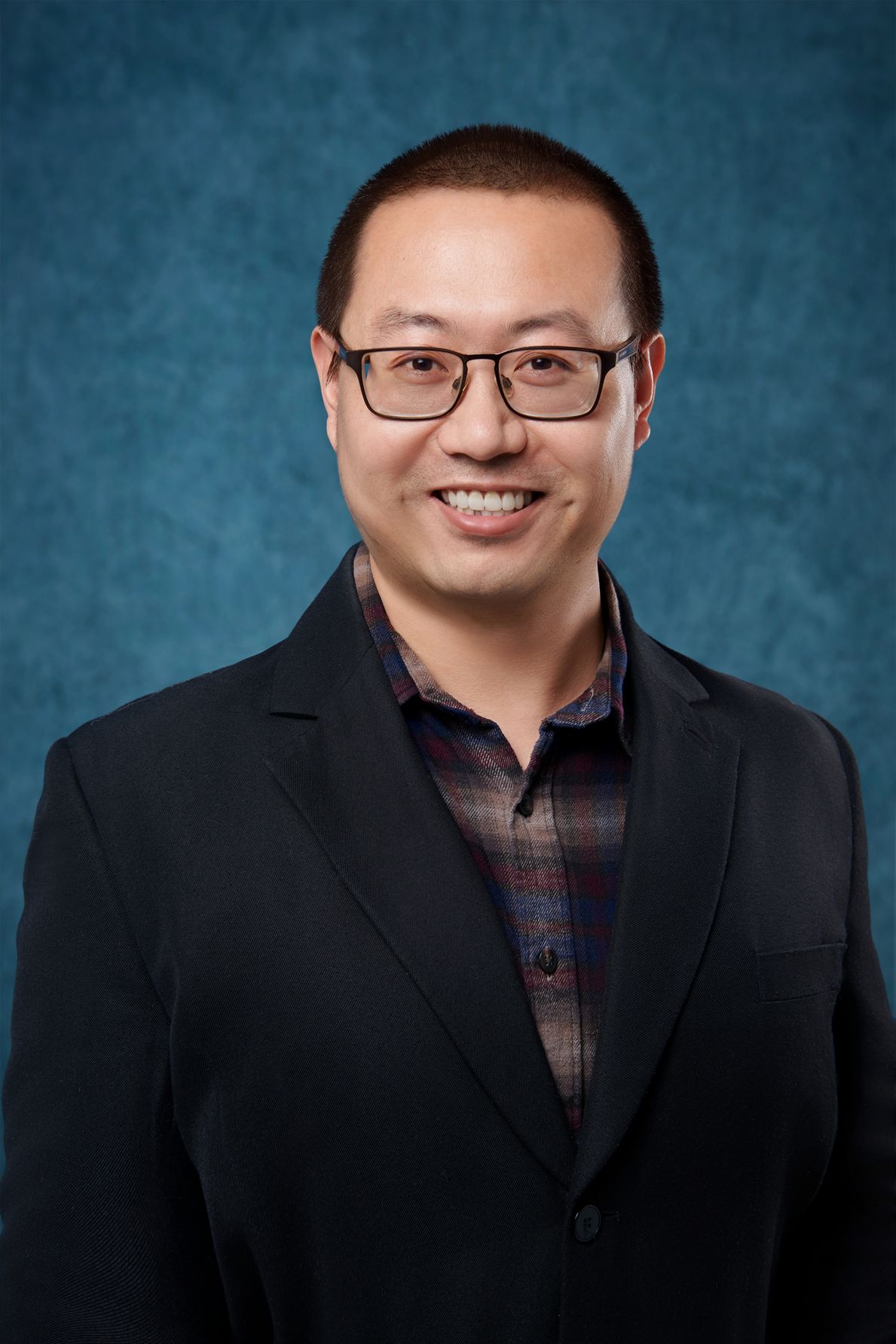}}]{Peng Sun} (Senior Member, IEEE) received the B.Eng. degree in electrical engineering and automation from Soochow University, China, in 2008, the M.Sc. degree in electrical and computer engineering from Lakehead University, Canada, in 2010, and the Ph.D. degree in electrical and computer engineering from the University of Ottawa, Canada, in 2016. He is currently a tenure-track Assistant Professor of data science with Duke Kunshan University and an Adjunct Professor with the University of Ottawa. His research interests include intelligent transportation systems, the Internet of Vehicles, cross-layer optimization, and network survivability. He serves as an Associate Editor for ACM Computing Surveys.
\end{IEEEbiography}

\begin{IEEEbiography}[{\includegraphics[width=1in,height=1.25in,clip,keepaspectratio]{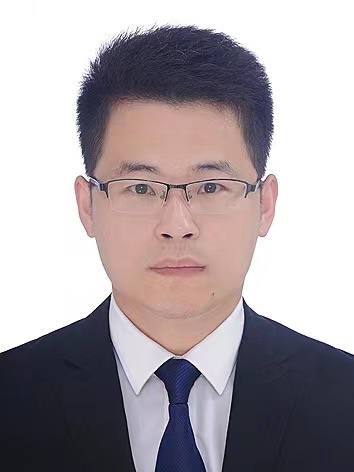}}]{Lulu Guo} (Member, IEEE) received the B.S. degree in vehicle engineering and the Ph.D. degree in control engineering from Jilin University, Changchun, China, in 2014 and 2019, respectively.

  He is currently a Research Professor at Tongji University, Shanghai, China. Before joining Tongji University, he was a Postdoctoral Research Associate with the University of Georgia, Athens, GA, USA. His current research interests include advanced vehicle control, energy management, and vehicle cybersecurity.
  
\end{IEEEbiography}

\begin{IEEEbiography}[{\includegraphics[width=1in,height=1.25in,clip,keepaspectratio]{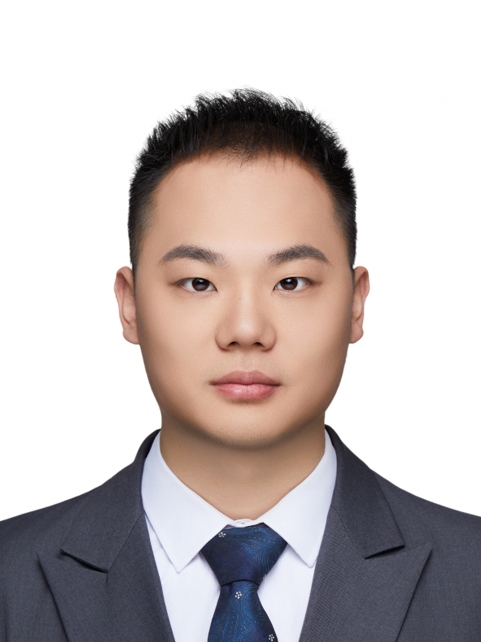}}]{Yang Liu} (Member, IEEE) received the B.S. degree (with honors) in automation from Nanjing University, Nanjing, China, in 2020, and the Ph.D. degree in computer science from Fudan University, Shanghai, China, in 2025. From 2023 to 2025, he was a Visiting Scholar with the University of Toronto, Toronto, ON, Canada, under a joint Ph.D. program. He is currently an Assistant Professor with Tongji University, Shanghai, China, where he leads the Embodied Perception and Intelligence Computing (EPIC) Lab. His research focuses on embodied perception with applications in autonomous driving systems. He has served as an Associate Editor for Discover Computing.
\end{IEEEbiography}

\begin{IEEEbiography}[{\includegraphics[width=1in,height=1.25in,clip,keepaspectratio]{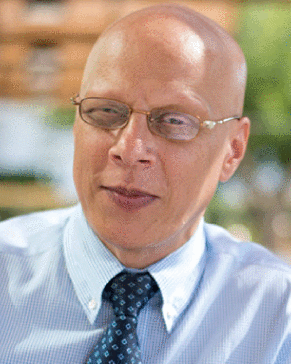}}]{Azzedine Boukerche} (Fellow, IEEE) is currently a Distinguished University Professor and holds a Canada Research Chair Tier-1 position with the University of Ottawa, where he is the Founding Director of the Paradise Research Laboratory, the DIVA Strategic Research Center, and the NSERC-CREATE TRANSIT Program. His research interests include autonomous and connected vehicles, sustainable sensor networks, wireless networking and mobile computing, and large-scale distributed and mobile systems. He is a Fellow of the Engineering Institute of Canada, the Canadian Academy of Engineering, and the American Association for the Advancement of Science, and serves as the Editor-in-Chief of ACM ICPS.
\end{IEEEbiography}

\begin{IEEEbiography}[{\includegraphics[width=1in,height=1.25in,clip,keepaspectratio]{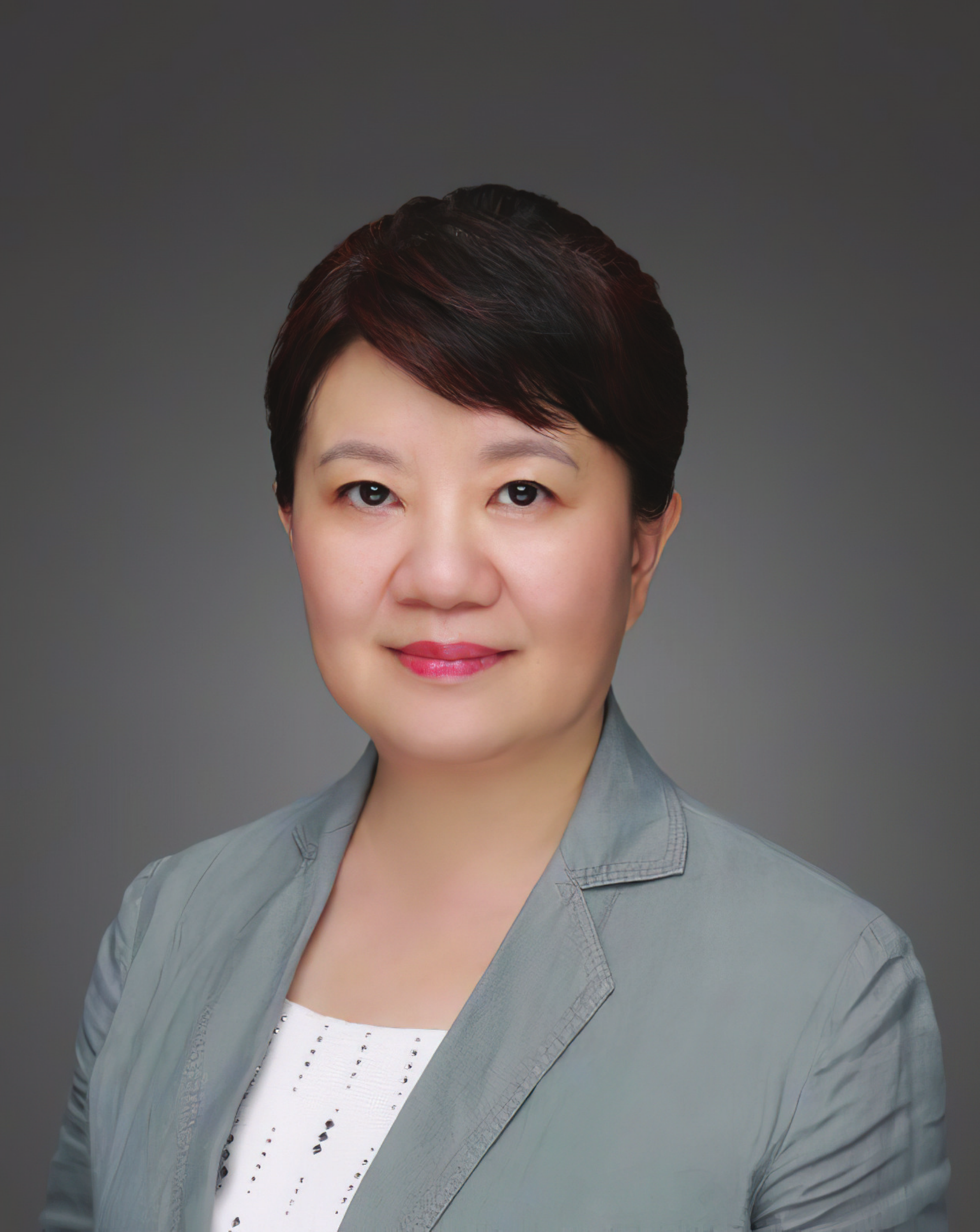}}]{Hong Chen} (Fellow, IEEE) received the B.S. and M.S. degrees in process control from Zhejiang University, China, in 1983 and 1986, respectively, and the Ph.D. degree in system dynamics and control engineering from the University of Stuttgart, Germany, in 1997.

She joined Jilin University of Technology, China, in 1986. From 1993 to 1997, she was a Wissenschaftlicher Mitarbeiter with the Institut f\"ur Systemdynamik und Regelungstechnik, University of Stuttgart. Since 1999, she has been a professor at Jilin University and later a Tang Aoqing Professor. From 2015 to 2019, she served as the Director of the State Key Laboratory of Automotive Simulation and Control. In 2019, she joined Tongji University as a distinguished professor. Her current research interests include model predictive control, nonlinear control and applications in mechatronic systems focusing on automotive systems. 
  
Prof. Chen is a Fellow of the Chinese Association of Automation and a Fellow of the Institute of Electrical and Electronics Engineers.
  
\end{IEEEbiography}

\end{document}